\documentclass[a4paper,10pt]{article}
\usepackage[utf8]{inputenc}
\usepackage[T1]{fontenc}    
\usepackage[english]{babel}

\usepackage{hyperref}       
\usepackage{url}            
\usepackage{booktabs}       
\usepackage{graphicx}
\usepackage[a4paper,margin=3cm]{geometry}
\usepackage{amsfonts}

\usepackage{xcolor}         
\usepackage{multirow}
\usepackage{bm}
\usepackage{subcaption} 
\usepackage{multicol}
\usepackage{float}  
\definecolor{col_better}{HTML}{00AA00}

\usepackage{numprint}
\npthousandsep{\,}

\usepackage[font=small,labelfont=bf,tableposition=top]{caption}
\DeclareCaptionLabelFormat{andtable}{#1~#2  \&  \tablename~\thetable}

\newcolumntype{P}[1]{>{\centering\arraybackslash}p{#1}}
\usepackage{longtable}

\hypersetup{
    colorlinks = true,
    linkcolor = .,
    citecolor = .,
    urlcolor = {blue},
}

\usepackage{authblk}

\title{Automatic Die Studies Benchmark}
\author[1]{Hervé Le Borgne\thanks{corresponding author: herve.le-borgne@cea.fr}}
\author[2]{Héloïse Aumaître}
\author[1]{Clément Cornet}
\author[3]{Julien Olivier}
\author[1]{Romaric Besançon}
\author[2]{Thomas Faucher}

\affil[1]{Université Paris-Saclay, CEA, List, F-91120, Palaiseau, France}
\affil[2]{Centre d’Études Alexandrines (UAR 3134 CNRS/Ifao)}
\affil[3]{Bibliothèque Nationale de France}

\date{}

\begin{document}
\maketitle

\section{Introduction}
In the domain of numismatics and ancient economy, die studies are the best way to understand the mint outputs and therefore the relation of coinage to Politics and History. A die study consists in comparing each coin of a series to define the number of engraved tools that were used to strike coins. For large series, it is humanly impossible, thus motivating to do it automatically, in particular with computer vision approaches.

Several such approaches exist but each is evaluated on different data, which is most of the time kept private, making them difficult to compare. We thus release several sets of coin images, with the corresponding ground truth (manual die studies), and a set of programs to easily estimate the performances of the automatic approaches and analyze their errors. The corresponding material is available at~\href{https://github.com/hleborgne/ADSbench}{this address}.

The five datasets are based on two collections for which manual die studies have been conducted: they constitute the ground truth for the automatic performance estimation. The first one, Paphos~\cite{olivier2017paphos}, is quite large (2482 images) and both the obverse and reverse images are provided. The images have nevertheless a relatively low resolution. Hence, we also release the obverse of a smaller collection of 106 images which 63 are annotated, Gezeir~\cite{faucher2006gezeir}, with higher resolution. From the two sets of Paphos, we also identified subsets with images that are expected to be harder to process. Globally, we thus provide five datasets and ground truth to estimate the performance of an automatic approach, that vary in terms of size, difficulty and image resolution. The datasets are summarized in~\autoref{tab:dataset_summary} and detailled in~\autoref{sec:datasets}.

\begin{table}[tb]
    \centering
    \begin{tabular}{c c c c}
    \toprule
    Dataset & $n$ & $d$ & image resolution \\
    \midrule
     Paphos obv & 2482 & 648 & $309\times 296 \pm 19\times 13$\\
     Paphos rev & 2482 & 2062 & $309\times 296 \pm 19\times 13$ \\
     PaphosHard obv & 391 & 105 & $308\times 295 \pm 21\times 14$\\
     PaphosHard rev & 638 & 417 & $306\times 293 \pm 20\times 14$ \\
     Gezeir Zeus obv  & 106 (63)  & 28 & $2048\times 1536 \pm 0\times 0$\\
    \bottomrule
    \end{tabular}
    \caption{Overview of the five datasets in the benchmark, with their respective number of image $n$, number of dies $d$ and average image resolution (with satndard deviation).}
    \label{tab:dataset_summary}
\end{table}

We propose to report five metrics to estimate the performances. Beyond the classical Precision and Recall, we selected three metrics of the Clustering literature which are complementary and avoid some known biases in such a context. These choices are detailed and justified in~\autoref{sec:metrics}.

We evaluate a baseline approach on these datasets and report the performance in \autoref{sec:expes}. In addition to the raw performances, we also detail the hardware used to conduct the experiments and the duration of the experiments.

\section{Datasets}\label{sec:datasets}

The datasets we consider are summarized in \autoref{tab:dataset_summary}. 

\textbf{Paphos obv} and \textbf{Paphos rev} are derived from the Paphos hoard~\cite{olivier2017paphos}. Both obverse and reverse datasets have $n=2484$ images but ground truth is available for only 2 482 of them in both cases (the missing ground truth is not the same for the obverse and reverse datasets). There are $d=648$ and $d=2062$ dies respectively. Original images were left-right split in the middle to get each dataset. We used the low-resolution images as provided, without any preprocessing. The images of both dataset have a size of $309\times 296 \pm 19\times 13$ on average. The ratio between the number of images (coins) and the number of dies is also significantly different for both datasets, with a characterological index $n/d\approx 3.8$ for obverse images and $n/d\approx 1.2$ for reverse.

The \textbf{Gezeir Zeus obv} dataset has 106 images, which 63 were annotated in~\cite{faucher2006gezeir}. In addition to the coin, the images also contain a rule and a paper label. Images are larger than Paphos, all having the same resolution of $2048\times 1536$.

We also identified two subsets of Paphos obv/rev, namely \textbf{PaphosHard obv} and \textbf{PaphosHard rev}, which contain harder images to identify the dies. For this, we run several baselines approaches, and kept the images that led to wrong clusters only. The baselines consisted in several flavors of \cite{cornet2024automaticdiestudiesancient}, which is moreover non strictly deterministic. The resulting datasets have then intermediate sizes, with few hundred images each.

\begin{figure}
    \centering
    \includegraphics[width=\linewidth]{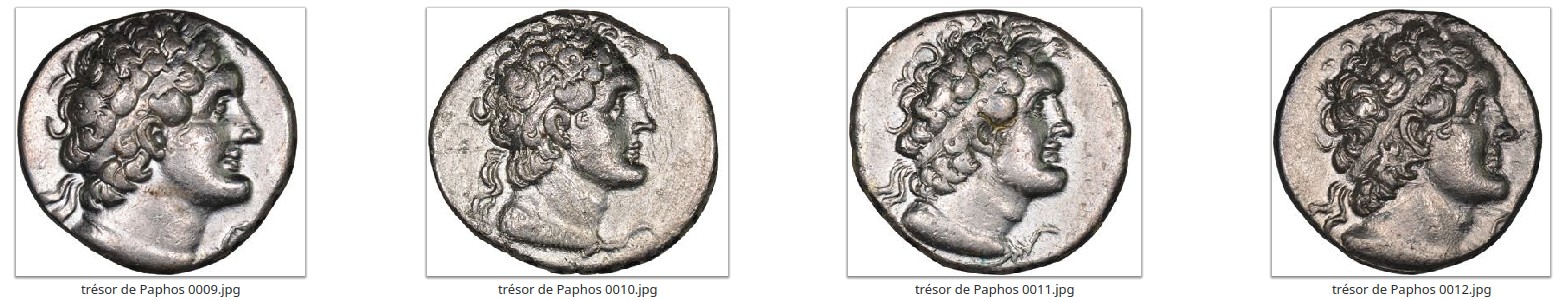}

    \includegraphics[width=\linewidth]{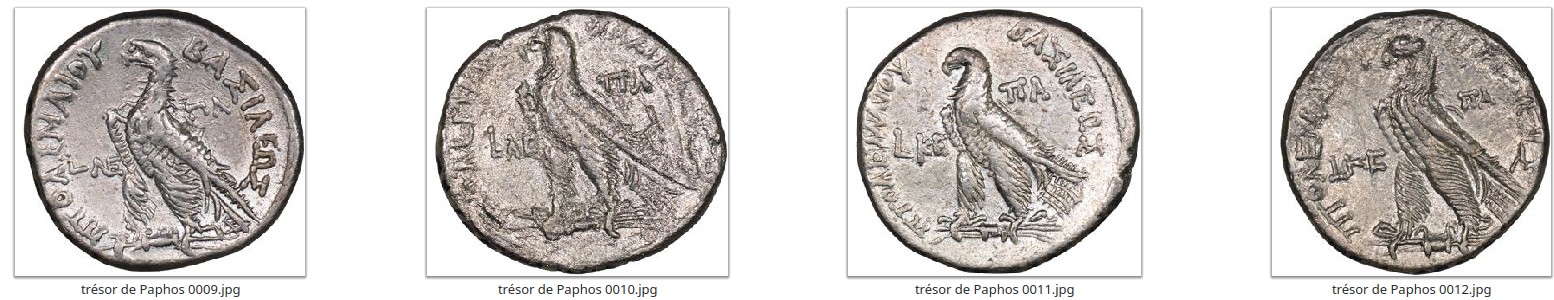}
    
    \includegraphics[width=\linewidth]{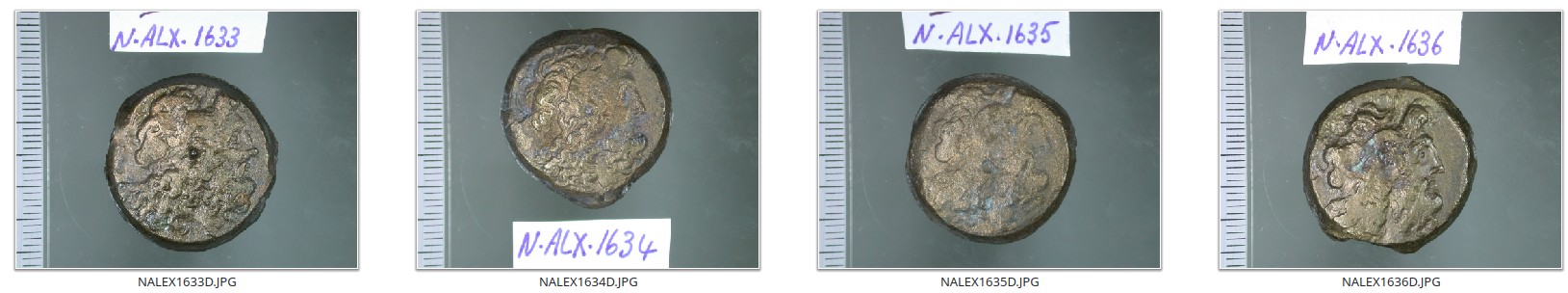}
    \caption{Example of images from Paphos obverse (top), Paphos reverse (middle) and Gezeir Zeus obverse (bottom)}
    \label{fig:extract_datasets}
\end{figure}

\section{Metrics}\label{sec:metrics}
The result of an automatic study is a partition of all coins, grouped into clusters (each cluster is thus considered as a die). If one has a ground truth established by human experts, we can compute performance metrics of the automatic study. First, let define true/false positive/negative based on the number of pairs in each situation:
\begin{center}
\begin{tabular}{ll c c}
  \toprule
     &&  \multicolumn{2}{c}{pairs \textit{predicted} in} \\
     &&  different clusters & same cluster \\
    \multirow{2}{*}{pairs \textit{actually} in} &different clusters & TN & FP \\
                                &same clusters & FN & TP \\
    \bottomrule
\end{tabular}
\end{center}

From these quantities, one can thus consider the \textbf{recall} $\frac{TP}{TP+FN}$ and \textbf{precision} $\frac{TP}{TP+FP}$. Their geometric mean is the Fowlkes-Mallows index (FMI)~\cite{fowlkes1983fmi}:
\begin{equation}
    FMI = \frac{TP}{\sqrt{(TP+FP)(TP+FN)}} \in [0,1]
\end{equation}

The Rand Index (RI) $\frac{TP+TN}{TP+TN+FP+FN}$ is similar to the average accuracy. However, it does not take into account for random chance, potentially inflating similarity scores. The adjusted Rand index (ARI)~\cite{hubert1985ari} corrects for this by incorporating the expected similarity under random clustering:

\begin{equation}
    ARI = \frac{RI-E_{RI}}{max(RI) - E_{RI}} \in [-0.5,1]
\end{equation}

where $E_{RI}$ is the expected Rand index of random labelling. 
A value of zero corresponds to random clustering agreement while negative values reflect worse-than-random clustering agreement.

Finally, the Adjusted Mutual Information (AMI)~\cite{vinh2010ami}  is an adjustment of the Mutual Information (MI) of two partitions to account for the fact that the MI is generally higher for two partitions with a larger number of clusters, regardless of whether there is actually more information shared. For two partition $U$ and $V$, it is defined as:

\begin{equation}
    AMI = \frac{MI(U,V) - E[MI(U,V)]}{ Op(H(U),H(V)) - E[MI(U,V)]} \in [0,1]
\end{equation}

where $H(.)$ is the entropy, $MI(.,.)$ is the mutual information, $E[.]$ is the expectation and $Op$ is an operator that can be the minimum, maximum, geometric or arithmetic mean. This last is used in the following.

It also exists the Normalized Mutual Information (NMI), generalized into the V-measure~\cite{rosenberg2007vmeasure}. This last is the harmonic mean between \textit{homogeneity} and \textit{completeness}, themselves defined from the conditional entropy of the class distribution given the proposed clustering. However, we do not report this last metric, which is difficult to interpret and does not provide significant additional interesting information compared to the metrics already considered.

\section{Experimental Results}\label{sec:expes}
We tested the approach of Cornet et al.~\cite{cornet2024automaticdiestudiesancient}. In the vein of CADS~\cite{taylor2020computer} the approach consist of matching each pair of images from local descriptor and then of applying a clustering method, each group being assimilated to a die. While CADS relies on the fast-to-compute but handcrafted local features approach ORB ~\cite{rublee2011orb}, Cornet \textit{et al.} rely on local features that are identified with Xfeat~\cite{potje2024xfeat}, a deep neural network pre-trained on building images. Their main novelty nevertheless in the Adaptive Graph Label Propagation (AGLP) clustering approach that allows to determine the groups -- thus dies -- without any manual hyperparameter setting.

We applied the approach on the Paphos images (4 datasets) without preprocessing. For Gezeir, the 106 images were preprocessed to isolate the images from the background. For this, we considered a Yolo-v11-nano model~\cite{ultralytics2024yolo11} pretrained on COCO, then fine-tuned it to detect the coins with 60 manually annotated images. The actually processed images have thus a resolution of $1090\times 1093 \pm 35\times 33$. Note that for this particular dataset, the ruler is always on the left and the label usua above, both at an approximately fixed location, except for one coin. It is thus possible to isolate the coin images without cluttered background by extracting a fixed area on all images and processing manually on the exception. In a more general case however, the approach with the automatic coin detector remains fully automatic: it was used in our case. For Gezeir, the evaluation was made with the 63 annotations only.

The die studies were conducted on either a laptop with a single RTX 100 Ada GPU (6GB of VRAM) or a cluster computer with one or four A100 GPUs (40GB ou 80GB VRAM). The duration of the experiments, including the die study and its evaluation, is reported in \autoref{tab:time_baseline}. As expected, computation time grows roughly quadratically with the number of images of the dataset, since computing the similarity between all pairs takes most of the time. Comparing Paphos obv and rev, which have the same number of images, one can see that it roughly decreases linearly in time with the number of GPUs. With 4 A100 GPUs, it takes around one hour to get the automatic studies on Paphos (2482 images), while it required 6 person-weeks for the original manual study~\cite{olivier2017paphos}. 

The performance of the baseline are reported in \autoref{tab:perf_baseline}. For \texttt{Paphos obv} the performance is not very far from the manual ground truth, with all agglomerate metrics around 0.99. Even for the harder subset \texttt{PaphosHard obv}, these metrics significantly drop but still lies around 0.95. A similar behavior can be observed on \texttt{Paphos rev} and its difficult subset, with a drop around 10 points for all metrics. This last exhibits similar performance on the smallest dataset \texttt{Gezeir Zeus obv}, thereby leaving scope for improvement in future approaches.

\begin{table}[t]
    \centering
    \begin{tabular}{ccccccc}
    \toprule
      Dataset & AMI & ARI & FMI & Precision & Recall & Nb. dies found\\
      \midrule
      Papos obv & 0.991 & 0.989 & 0.989 & 0.985 & 0.993 & 643 \\ 
      Paphos rev & 0.875 & 0.873 & 0.876 & 0.948 & 0.810 & 2123 \\ 
      PaphosHard obv & 0.951 & 0.952 & 0.953 & 0.962 & 0.94.4 & 116 \\ 
      PaphosHard rev & 0.779 & 0.769 & 0.769 & 0.777 & 0.762 & 445 \\ 
      Gezeir Zeus obv & 0.769 & 0.737 & 0.752 & 0.847 & 0.667 & 34 \\ 
    \bottomrule
    \end{tabular}
    \caption{Performance of the approach AGLP+Xfeat~\cite{cornet2024automaticdiestudiesancient} on all datasets. Last column is the number of dies found by the approach.}
    \label{tab:perf_baseline}
\end{table}

\begin{table}[t]
    \centering
    \begin{tabular}{ccl}
    \toprule
      Dataset &  Time (sec) & GPU \\
      \midrule
      Paphos obv & 13302 & $1\times$A100-SXM4-80GB \\ 
      Paphos rev & 3682 & $4\times$A100-SXM4-40GB \\ 
      PaphosHard obv & 320 & $1\times$RTX 1000 Ada (6GB) \\ 
      PaphosHard rev & 851 & $1\times$RTX 1000 Ada (6GB)\\ 
      Gezeir Zeus obv & 16 & $4\times$A100-SXM4-80GB  \\ 
      Gezeir Zeus obv & 49 & $1\times$RTX 1000 Ada (6GB) \\ 
      \bottomrule
    \end{tabular}
    \caption{Computation time (in seconds) for the the baseline approach~\cite{cornet2024automaticdiestudiesancient}, with regards to all datasets and various hardware settings (number of GPUs $\times$ GPU type). It includes the die study (feature matching and clustering) and the evaluation. Possible preprocessing is not included.}
    \label{tab:time_baseline}
\end{table}

\section{Conclusion and Perspective}

We proposed a benchmark for automatic die studies, releasing five datasets and their annotations, as well as the programs to compute sound metrics of performance. The datasets exhibit an appreciable diversity in terms of size, difficulty, image resolution, background cluttering and characterological index.

This benchmark aims at being enriched with new datasets in the future. In particular, both Paphos and Gezeir are images of Ptolemaic coins in silver and copper. It would be interesting to include images of coins from other origins and made of other metals. The images of Gezeir have a cluttered background (ruler and paper label) but these distracting artifact could be more diverse. A limitation of the current datasets is that the images are relatively similar in quality. More difficult collection could include images of coins with a much larger variety of shooting conditions, including possible digitisation of an old publication. Images of coins with significant missing part would also be an interesting challenge to include.

Last, much larger datasets, with more than 10k images, would make sense, to benefit from the automatic approaches. However, providing the ground truth to evaluate the approaches would remain difficult, probably requiring an iterative interaction between numismatists and the results proposed by the algorithms.

\paragraph{Acknowledgement.} This work was partially funded by the Agence Nationale de la Recherche (ANR) for the STUDIES project ANR-23-CE38-0014-02.  It relied on the use of the FactoryIA supercomputer, financially supported by the Ile-de-France Regional Council.

\bibliographystyle{plain}
\bibliography{refs}

@inproceedings{rosenberg2007vmeasure,
  title={V-measure: A conditional entropy-based external cluster evaluation measure},
  author={Rosenberg, Andrew and Hirschberg, Julia},
  booktitle={Proceedings of the 2007 joint conference on empirical methods in natural language processing and computational natural language learning (EMNLP-CoNLL)},
  pages={410--420},
  year={2007}
}

@inproceedings{cornet2024automaticdiestudiesancient,
  title     = {Automatic Die Studies for Ancient Numismatics}, 
  author    = {Clément Cornet and Héloïse Aumaître and Romaric Besançon and Julien Olivier and Thomas Faucher and Hervé Le Borgne},
  year      = {2024},
  booktitle = {3rd International Workshop on Artificial Intelligence for Digital Humanities (AI4DH@ECCV)},
  url_code  = {https://github.com/ClementCornet/Auto-Die-Studies},
  url_PDF   = {https://arxiv.org/abs/2407.20876},
}

@misc{taylor2020computer,
  title={The Computer-Aided Die Study ({CADS}): A tool for conducting numismatic die studies with computer vision and hierarchical clustering},
  author={Taylor, Zachary McCord},
  howpublished = {Computer Science Honors Theses. 54},
  year={2020} 
}

@inproceedings{rublee2011orb,
  title={ORB: An efficient alternative to SIFT or SURF},
  author={Rublee, Ethan and Rabaud, Vincent and Konolige, Kurt and Bradski, Gary},
  booktitle={2011 International conference on computer vision},
  pages={2564--2571},
  year={2011},
  organization={Ieee}
}

@misc{ultralytics2024yolo11,
  author       = {Jocher, Glenn and Qiu, Jing},
  title        = {{Ultralytics YOLO11}},
  year         = {2024},
  howpublished = {\url{https://github.com/ultralytics/ultralytics}},
  note         = {Version 11.0.0}
}

@inproceedings{potje2024xfeat,
  title={XFeat: Accelerated Features for Lightweight Image Matching},
  author={Potje, Guilherme and Cadar, Felipe and Araujo, Andr{\'e} and Martins, Renato and Nascimento, Erickson R},
  booktitle={Proceedings of the IEEE/CVF Conference on Computer Vision and Pattern Recognition},
  pages={2682--2691},
  year={2024}
}

@incollection{olivier2017paphos,
  title     = {{EH 69. Le tr{\'e}sor de Paphos (IGCH 147 ; CH 2.106 ; 4.68)}},
  author    = {Olivier, Julien and Faucher, Thomas},
  booktitle = {{Egyptian Hoards I, The Ptolemies}},
  editor    = {Faucher, Thomas and Meadows, Andrew and Lorber, Catharine},
  publisher = {{Institut fran{\c c}ais d'arch{\'e}ologie orientale (IFAO)}},
  series    = {Biblioth{\`e}que d'{\'e}tude},
  volume    = {168},
  pages     = {258--315},
  year      = {2017},
  isbn      = {978-2-7247-0689-5},
  url       = {https://hal.science/hal-02510749},
  hal_id    = {hal-02510749}
}

@article{faucher2006gezeir,
  author = {Shahin, Mona and Faucher, Thomas},
  title = {Le trésor de {G}ézéïr (lac {M}ariout, {A}lexandrie)},
  year = {2006},
  url = {https://www.persee.fr/doc/numi_0484-8942_2006_num_6_162_2805},
  journal = {Revue Numismatique},
  volume = {6},
  number = {162},
  doi = {10.3406/numi.2006.2805},
  pages = {135--157}
}

@article{fowlkes1983fmi,
author = {E. B. Fowlkes and C. L. Mallows},
title = {A Method for Comparing Two Hierarchical Clusterings},
journal = {Journal of the American Statistical Association},
volume = {78},
number = {383},
pages = {553--569},
year = {1983},
publisher = {Taylor \& Francis},
doi = {10.1080/01621459.1983.10478008},
URL = { https://doi.org/10.1080/01621459.1983.10478008}
}

@article{hubert1985ari,
  author = {Hubert, L. and Arabie, P.},
  title = {Comparing partitions},
  year = {1985},
  journal = {Journal of Classification},
  issue = {2},
  pages = {193--218}
}

@article{vinh2010ami,
  author  = {Nguyen Xuan Vinh and Julien Epps and James Bailey},
  title   = {Information Theoretic Measures for Clusterings Comparison: Variants, Properties, Normalization and Correction for Chance},
  journal = {Journal of Machine Learning Research},
  year    = {2010},
  volume  = {11},
  number  = {95},
  pages   = {2837--2854},
  url     = {http://jmlr.org/papers/v11/vinh10a.html}
}

\end{document}